%% file: main.tex
\documentclass{article}
\usepackage{arxiv}
\usepackage{cleveref}
\makeatletter
\let\Cross\@undefined           % 把 marvosym 的版本“抹掉”
\let\Checkmark\@undefined
\makeatother
\usepackage{bbding}

\newcommand{\name}{TriMem\xspace}

\title{Long-Term Textual-Visual Memory for Streaming Video Understanding}

\author{Haijun Xiong\textsuperscript{\rm 1}, Junjie Zhou\textsuperscript{\rm 1}, Hao Wang\textsuperscript{\rm 2}\projectleader, Minghui Liao\textsuperscript{\rm 2}\projectleader, Ya-Qi Yu\textsuperscript{\rm 2}\projectleader, Wenyu Liu\textsuperscript{\rm 1}, and Bin Feng\textsuperscript{\rm 1}\corresponding}
\institute{
    \textsuperscript{\rm 1}Huazhong University of Science and Technology, \\
    \textsuperscript{\rm 2}Huawei Technologies Co., Ltd.\\
    \email{xionghj@hust.edu.cn}
}

\renewcommand{\headeright}{Xiong {\normalfont\itshape et al.}}

\begin{document}
\maketitle
\begin{abstract}
Streaming video understanding requires models to retain relevant history from continuously arriving observations under bounded memory and computation. Existing methods typically rely on either visual or textual memory, making it difficult to preserve both long-term semantic context and fine-grained visual evidence. To address this limitation, we propose \textbf{\name}, which, to the best of our knowledge, is the first framework for streaming video understanding to jointly maintain a recursively updated textual memory and separate persistent static and dynamic visual memories with distinct update rules. The textual memory compactly accumulates historical semantics, while the static visual memory consolidates static content through spatiotemporal merging into region-level representations. In contrast, the dynamic visual memory selectively retains transient evidence through entropy-aware temporal compression and adaptive capacity allocation. Together, the three memories combine high-level semantic context with fine-grained historical visual evidence under a fixed memory budget. Extensive experiments on streaming video understanding benchmarks demonstrate state-of-the-art performance and consistent gains across backbones with different capacities. \name also transfers effectively to offline long-video benchmarks, demonstrating its applicability beyond streaming scenarios. Code will be available at \url{https://github.com/Haijun-Xiong/TriMem}.
\end{abstract}

\input{1-intorduction}
\input{2-related-work}
\input{3-method}
\input{4-experiment}
\input{5-conclusion}
\input{6-acknowledgments}

\clearpage
\printbibliography[title={References}]

\clearpage
\appendix
\input{appendix}

\end{document}

%% file: 1-intorduction.tex
\section{Introduction}
Streaming video understanding requires multimodal models to perceive and reason over continuously arriving observations in applications such as embodied agents, autonomous systems, and interactive assistants~\citep{ProVideLLM,ViSpeak,VAM,Dispider,LyraV}. Unlike offline models that access a complete video, streaming models can use only the observations available at the current time and must respond with low latency under bounded memory and computation~\citep{WAT,LiveVLM,SimpleStream,StreamBridge,StreamForest,Flash-VStream}. Effectively retaining relevant historical information under these constraints remains a fundamental challenge in streaming video understanding.

\begin{figure}[!t]
    \centering
    \includegraphics[width=.6\columnwidth]{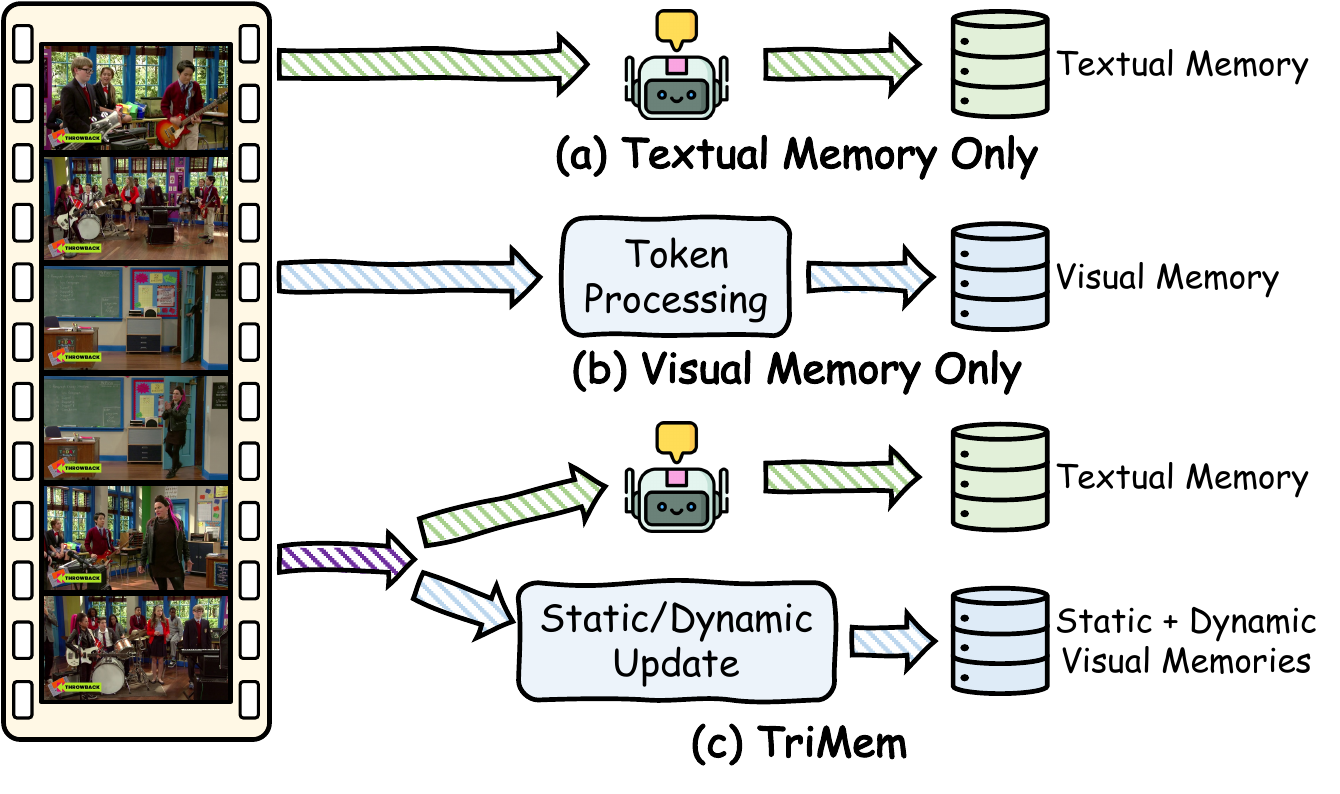}
    \caption{\textbf{Comparison of memory paradigms.} Existing methods typically maintain either textual or visual memory, whereas \name jointly maintains a textual memory together with complementary static and dynamic visual memories.}
    \label{fig:motivation}
\end{figure}

External memory provides a practical way to retain history within a bounded context window, but existing methods typically represent it in either visual or textual form. Visual-memory methods preserve compressed visual tokens or hierarchical visual features for detailed reasoning~\citep{WAT,MA-LLM,MovieChat,VideoLLaMB,StreamOV,FluxMem,WeaveTime}. However, most of them focus on a bounded set of recent or selected visual representations, rather than continually consolidating historical evidence into a persistent visual memory spanning the stream. Consequently, fine-grained visual information from the distant past may no longer be available for later queries. Textual-memory methods can recursively summarize long-term events and scene states in compact language representations~\citep{VST,OASIS,StreamChat}, but inevitably omit object appearance, spatial correspondence, and subtle visual changes. These limitations motivate a unified textual-visual memory that preserves both long-term semantic context and historical visual evidence, as illustrated in \autoref{fig:motivation}.

Maintaining long-term visual evidence within a bounded memory is challenging because video content exhibits heterogeneous temporal behavior. Backgrounds, scene layouts, and persistent objects remain static over extended periods, whereas actions, interactions, and state transitions are transient and may appear only briefly. Existing methods generally compress visual history without explicitly accounting for this distinction~\citep{FlexMem,ReWind,STC,SAVEMem}. Treating all visual content with a uniform retention and compression strategy can either waste memory on repeated static observations or suppress short-lived dynamic evidence. These contrasting temporal characteristics call for dedicated memory mechanisms for static and dynamic content.

To address these challenges, we propose \textbf{\name}, which, to the best of our knowledge, is the first streaming video understanding framework to jointly maintain a recursively updated textual memory and two persistent visual memories with distinct update rules for static and dynamic content. The textual memory distills historical semantics into a compact representation, enabling long-term semantic accumulation within a bounded context length. In parallel, visual tokens are decomposed according to their temporal stability. Static content is progressively consolidated through spatiotemporal merging to form compact region-level representations, whereas dynamic content is retained through entropy-aware temporal compression and adaptive capacity allocation under a fixed memory budget. During inference, the model jointly reasons over the current observations and the three complementary memories. Extensive experiments on streaming video understanding benchmarks demonstrate that \name achieves state-of-the-art performance while operating under a fixed memory budget. The improvements across backbones with different capacities further validate the generality of the proposed memory design. Moreover, \name transfers effectively to offline long-video benchmarks, demonstrating the broader applicability of the proposed textual-visual memory framework. Our contributions are summarized as follows:
\begin{itemize}
    \item We propose \name, which, to the best of our knowledge, is the first streaming video understanding framework to preserve long-term history through recursive textual memory and persistent static and dynamic visual memories with distinct update rules.
    \item We introduce complementary static and dynamic visual memories: the former progressively consolidates static content through spatiotemporal merging, while the latter retains transient evidence through entropy-aware temporal compression and adaptive capacity allocation.
    \item Extensive experiments establish state-of-the-art streaming performance and effective transfer to offline long-video understanding.
\end{itemize}

%% file: 2-related-work.tex
\section{Related Work}
Streaming VideoLLMs extend offline models to causally process continuously arriving observations. One line of work~\citep{VideoLLM-online,R3-Streaming,VideoStreaming,Streamo,StreamingVLM,VideoLLaMB,TimeChat-Online} introduces streaming-specific training objectives and instruction data, recurrent interfaces, or incremental visual encoding. Another line progressively updates reasoning or decision states as new observations arrive, enabling evidence-aligned responses over the stream~\citep{ThinkStream,Thinking-QwenVL}. Together, these studies establish online perception and reasoning, while retaining long-term history under bounded memory requires dedicated mechanisms.

Memory-based methods retain history through visual, latent, or semantic representations. Visual-memory methods store compressed frame features, visual tokens, recurrent memory tokens, or hierarchical representations~\citep{StreamingTOM,ReWind,VideoScaffold,SelectStream,MA-LLM,MovieChat,STC,SAVEMem,FluxMem,StreamForest,Flash-VStream}. They control memory cost through frame selection, temporal pruning, feature reuse, hierarchical organization, or spatiotemporal consolidation. Related visual-token pruning methods instead target input efficiency. For example, PruneVid~\citep{PruneVid} merges temporally static and spatially similar tokens and further prunes tokens irrelevant to the query. KV-memory methods manage the internal states of the language model through cache selection, retrieval, compression, merging, eviction, or hierarchical reuse~\citep{StreamKV,ReKV,ProtoKV,InfiniPot-V,LiveVLM,DSCache,MuKV,StreamMem,HERMES}. Textual or semantic-memory methods recursively summarize past observations into compact descriptions or event-level states, providing efficient high-level context over long streams~\citep{VST,OASIS,StreamChat}. Although these memory designs improve access to historical information, most rely on a single memory form; moreover, visual-memory methods generally apply a common update strategy to content with different temporal characteristics. In contrast, \name combines recursive textual summarization with complementary static and dynamic visual memories to retain both long-term semantic context and fine-grained visual evidence under a fixed memory budget.

%% file: 3-method.tex
\begin{figure}[!t]
    \centering
    \includegraphics[width=\columnwidth]{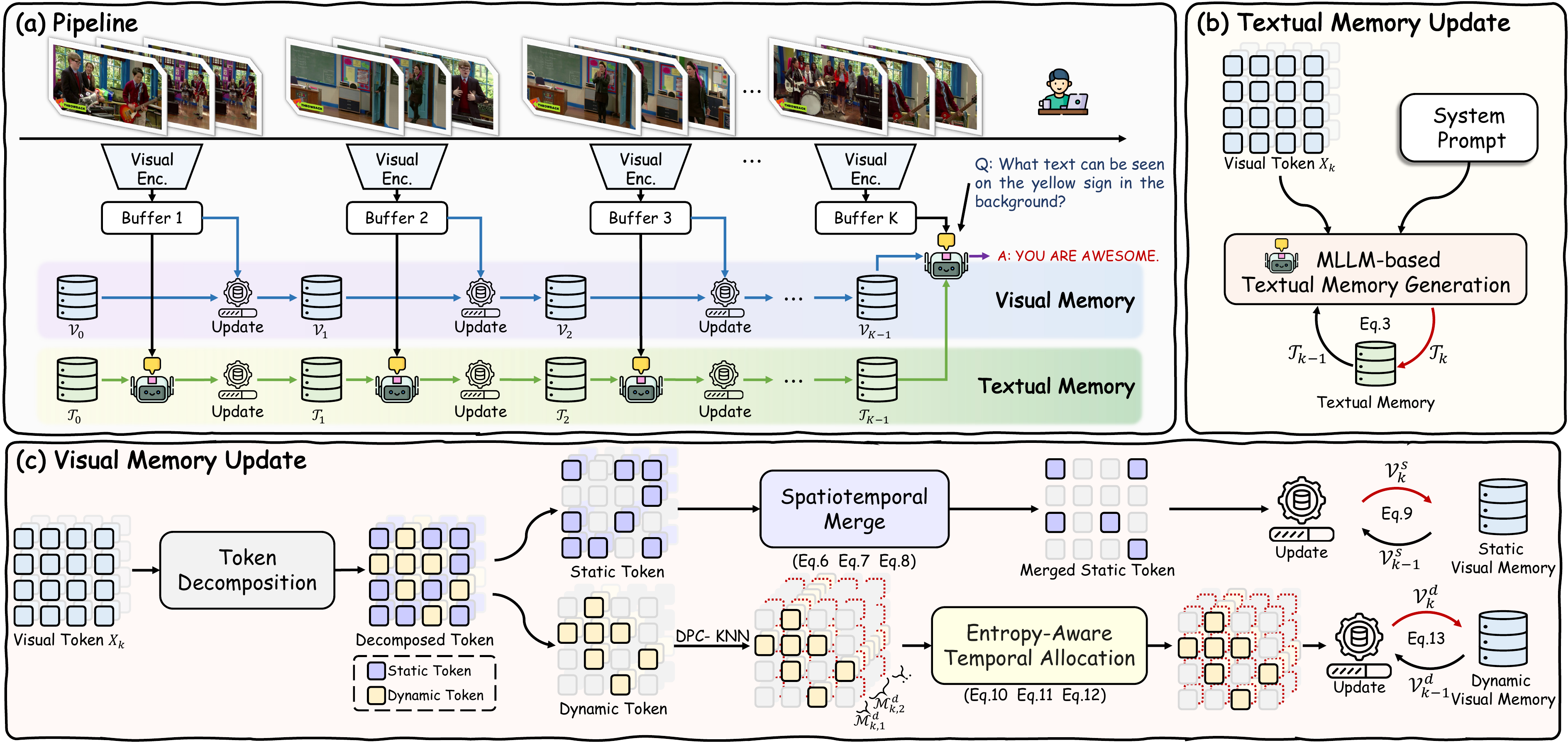}
    \caption{(a) Overall pipeline of \name, (b) textual memory update, and (c) static and dynamic visual memory updates.}
    \label{fig:pipeline}
\end{figure}

\section{Method}
\subsection{Pipeline}
As illustrated in \autoref{fig:pipeline}, \name processes an incoming video stream causally while maintaining complementary textual and visual memories. Each frame $I_{k,l}$ is encoded by the visual encoder $f_{\mathrm{vis}}$ immediately upon arrival, and its visual tokens are stored in the current buffer. After $L$ frames have been observed, the buffered tokens form:
\begin{equation}
    X_k = \{f_{\mathrm{vis}}(I_{k, l})\}_{l=1}^{L} = \{x_{k, l, i}\}_{l=1, i=1}^{L,N}\in\mathbb{R}^{L \times N \times d},
\end{equation}
where $k$ indexes the memory-update cycle, $l$ is the local frame index within that cycle, and $t_{k,l} = (k - 1) L + l$ denotes the global frame timestamp. Moreover, $N$ is the number of visual tokens per frame and $d$ is their feature dimension.

\name maintains a textual memory $\mathcal{T}_k$, a static visual memory $\mathcal{V}_k^s$, and a dynamic visual memory $\mathcal{V}_k^d$. During the $k$-th update cycle, the available states $\mathcal{T}_{k-1}$, $\mathcal{V}_{k-1}^s$, and $\mathcal{V}_{k-1}^d$ summarize the observations consolidated in previous cycles. If a query $q$ arrives before the counter reaches $L$, the MLLM answers using these memories together with the visual tokens $X_{k, \leq \ell}$ accumulated from the $\ell$ currently observed frames:
\begin{equation}
    \mathrm{ans} = \Phi_{\mathrm{ans}} \left(\mathcal{T}_{k-1}, \mathcal{V}^{s}_{k-1}, \mathcal{V}^{d}_{k-1}, X_{k, \leq \ell}, q \right),
\end{equation}
where $\Phi_{\mathrm{ans}}$ is the MLLM-based answer generator. Query answering does not interrupt frame encoding or update the memories. When the counter reaches $L$, the complete token set $X_k$ updates all three memories, producing $\mathcal{T}_k$, $\mathcal{V}_k^s$, and $\mathcal{V}_k^d$. The buffer is then cleared, the frame counter is reset, and the next memory-update cycle begins.

\subsection{Textual Memory}
Visual memories retain fine-grained appearance and spatial evidence, but high-level information such as event progress, object relationships, and scene transitions can be represented more compactly in language. We therefore maintain a bounded textual memory that summarizes the evolving semantic state of the observed stream. Rather than storing an independent description for each completed buffer, which would introduce repeated and fragmented information while continuously expanding the context, \name uses $X_k$ to recursively rewrite a single summary:
\begin{equation}
    \mathcal{T}_k = \Phi_{\mathrm{text}} \left( \mathcal{T}_{k-1}, X_k; \mathcal{P}_{\mathrm{text}} \right),
\end{equation}
where $\Phi_{\mathrm{text}}$ is the MLLM-based memory updater and $\mathcal{P}_{\mathrm{text}}$ instructs it to incorporate new events, revise outdated states, and preserve relevant history. The memory is initialized as $\mathcal{T}_0 = \varnothing$ and constrained to a fixed maximum length. This cycle-level update preserves semantic continuity without accumulating independent descriptions, while the visual memories provide the detailed evidence required for grounding.

\subsection{Visual Memory}
Textual summaries inevitably omit appearance details, spatial structure, and subtle state changes, whereas retaining all historical visual tokens is impractical because video streams contain substantial temporal redundancy. To preserve complementary visual evidence under bounded capacity, \name maintains static and dynamic visual memories that consolidate temporally persistent content and retain temporally varying content through dedicated compression strategies.

\textbf{Static and Dynamic Token Decomposition.} For each spatial position $i$ in the completed token set $X_k$, we measure temporal stability by averaging the pairwise cosine similarities of its tokens across the $L$ frames, with $\cos(a,b) = \frac{a^{\top} b}{(\|a\|_2 \|b\|_2)}$:
\begin{equation}
    \bar{s}_{k,i} = \frac{2}{L(L-1)} \sum_{1 \leq p < q \leq L} \cos(x_{k,p,i}, x_{k,q,i}).
\end{equation}
A higher score indicates temporally consistent content, whereas a lower score reflects greater variation. We then apply Otsu thresholding~\citep{Otsu} to determine an adaptive threshold by maximizing the between-class variance:
\begin{equation}
    \begin{gathered}
        \hat{s}_{\mathrm{otsu}} = \arg\max_{\hat{s}}\,\omega_s(\hat{s})\omega_d(\hat{s})\big(\mu_s(\hat{s}) - \mu_d(\hat{s})\big)^2 \\
        \mathcal{I}^{s}_{k} = \{ i \mid \bar{s}_{k,i} \geq \hat{s}_{\mathrm{otsu}} \}, \qquad \mathcal{I}^{d}_{k} = \{ i \mid \bar{s}_{k,i} < \hat{s}_{\mathrm{otsu}} \}.
    \end{gathered}
\end{equation}
Here, $\omega_s(\hat{s})$ and $\omega_d(\hat{s})$ are the subset proportions, and $\mu_s(\hat{s})$ and $\mu_d(\hat{s})$ are their corresponding means. Positions in $\mathcal{I}_k^s$ are temporally aggregated and spatially merged into region prototypes for updating the static memory. In contrast, tokens at positions in $\mathcal{I}_k^d$ retain their spatial identities and are selected based on temporal variation before being stored in the bounded dynamic memory.

\textbf{Static Token Merging and Memory Update.} For each $i\in\mathcal{I}_k^s$, similarity-aware temporal weighting aggregates its observations across $L$ frames into a position-level prototype:
\begin{equation}
    \begin{gathered}
        \tilde{x}^{s}_{k,i} = \sum_{l=1}^{L} \lambda_{k,l,i} \cdot x_{k,l,i}, \qquad \bar{x}_{k,i} = \frac{1}{L} \sum_{l=1}^{L} x_{k,l,i}, \\ 
        \lambda_{k,l,i} = \frac{\exp(\cos(x_{k,l,i}, \bar{x}_{k,i}) / \tau_w)}{\sum_{r=1}^{L} \exp(\cos(x_{k,r,i}, \bar{x}_{k,i}) / \tau_w)},
    \end{gathered}
\end{equation}
where $\tau_w$ is a temperature parameter. Tokens that are more consistent with the temporal mean receive larger weights, reducing the influence of noisy observations.

We next construct an undirected graph over $\mathcal{I}_k^s$, connecting adjacent positions with sufficiently similar prototypes:
\begin{equation}
    \cos(\tilde{x}^{s}_{k,i}, \tilde{x}^{s}_{k,j}) > \tau_c, \qquad j \in \mathcal{N}_3(i) \, \text{and} \, j \neq i.
\end{equation}
Here, $\mathcal{N}_3(i)$ denotes the valid $3 \times 3$ neighborhood centered at position $i$, and $\tau_c$ is the similarity threshold. The connected components define spatial clusters $\{\mathcal{C}^{s}_{k,m}\}_{m=1}^{M_k}$. Each cluster is represented by a consistency-weighted region prototype:
\begin{equation}
    r^{s}_{k,m} = \frac{\sum_{i \in \mathcal{C}^{s}_{k,m}} w^{s}_{k,i} \cdot \tilde{x}^{s}_{k,i}}{\sum_{i\in\mathcal{C}^{s}_{k,m}} w^{s}_{k,i}}, \quad w^{s}_{k,i} = \frac{\bar{s}_{k,i}-\hat{s}_{\mathrm{otsu}}}{1 - \hat{s}_{\mathrm{otsu}} }.
\end{equation}
Thus, positions with higher temporal stability contribute more strongly to the region representation.

The region prototypes are accumulated in a fixed-size static memory $\mathcal{V}^{s}_{k} = \{(m^{s}_{k,i}, n^{s}_{k,i})\}_{i=1}^{N}$, where each slot stores an accumulated representation and its update count. For every $i \in \mathcal{C}^{s}_{k,m}$, the corresponding slot is updated by cumulative averaging:
\begin{equation}
    m^{s}_{k,i} = \alpha_{k, i} \cdot m^{s}_{k-1, i} + (1-\alpha_{k, i}) \cdot r^{s}_{k, m}.
\end{equation}
With zero-initialized update counts, an uninitialized slot directly adopts its first region prototype; subsequent updates apply cumulative averaging with $\alpha_{k,i}$ determined by $n^s_{k-1,i}$. Updated counts are incremented, while uncovered slots remain unchanged.

\textbf{Entropy-aware Temporal Compression and Dynamic Memory Update.} To retain transient evidence without losing spatial correspondence, dynamic memory is updated through cycle-level frame selection, when necessary, by capacity-aware recompression of the accumulated memory.

We average the dynamic tokens within each frame to obtain frame-level representations and apply DPC-KNN~\citep{du2016study} to obtain $S = \rho L$ clusters, where $\rho$ controls the temporal granularity. We then post-process the assignments to enforce temporal continuity. For each cluster, we retain its longest contiguous run and reassign any remaining discontinuous fragments to the temporally adjacent cluster with the closest centroid in the frame-level feature space, preserving $S$ nonempty consecutive segments. The resulting segments are denoted by $\{\mathcal{M}^{d}_{k,s}\}_{s=1}^{S}$. This procedure adapts segment boundaries to changes in dynamic content rather than fixed temporal intervals.

Within each segment, we estimate token-level variation by matching each dynamic token to the most similar token in a local spatial neighborhood of its valid adjacent frames:
\begin{equation}
    g^{d}_{k,l,i} = 1 - \frac{1}{|\mathcal{D}_l|} \sum_{\Delta \in \mathcal{D}_l} \max_{j \in \mathcal{N}_3(i)} \cos\left(x_{k,l,i}, x_{k,l+\Delta,j}\right).
    \label{equ:score}
\end{equation}
Here, $\mathcal{D}_l$ contains the offsets in $\{-1,1\}$ whose neighboring frames belong to $\mathcal{M}^{d}_{k,s}$. Consequently, only the available neighbor is used at a segment boundary; for a single-frame segment with no valid neighbor, its variation scores are set to zero. Local spatial matching accommodates small object displacements between adjacent frames.

The normalized variation scores $\{p^{d}_{k,l,i}\}$ of $\{g^{d}_{k,l,i}\}$ define a probability distribution over the dynamic tokens in each segment, from which we compute the normalized entropy:
\begin{equation}
    H^{d}_{k,s} = - \frac{1}{\log |\Omega_{k,s}|} \sum_{(l,i) \in \Omega_{k,s}} p^{d}_{k,l,i} \cdot \log p^{d}_{k,l,i},
\end{equation}
where $\Omega_{k,s} = \mathcal{M}^{d}_{k,s} \times \mathcal{I}^{d}_{k}$. A larger entropy indicates that temporal variation is distributed across more tokens. Given a total frame budget $B = \gamma L$, with retention ratio $\gamma$, we assign each segment the allocation weight:
\begin{equation}
    w^{d}_{k,s} = |\mathcal{M}^{d}_{k,s}| \cdot H^{d}_{k,s}.
\end{equation}
Frame quotas are computed proportionally to these weights and rounded down. The remaining budget is assigned in descending order of the fractional remainders, ensuring that the integer allocations $\{b^{d}_{k,s}\}$ sum to $B$. Each allocation is capped by its segment length, with any excess redistributed by the same rule. Within a segment, frames are ranked by the mean variation score of their dynamic tokens, and the top-$b^{d}_{k,s}$ frames are retained. Their dynamic tokens, timestamps, and spatial positions form the candidate set $\mathcal{A}^{d}_{k} = \{(x_{k,l,i}, t_{k,l}, \mathrm{pos}(i))\}$.

The selected tokens are appended chronologically to form $\widetilde{\mathcal{V}}^{d}_{k}=\mathcal{V}^{d}_{k-1}\mathbin{\Vert}\mathcal{A}^{d}_{k}$. If its size does not exceed the token capacity $M_d$, it directly becomes $\mathcal{V}^{d}_{k}$. Otherwise, $\widetilde{\mathcal{V}}^{d}_{k}$ is partitioned into $W$ consecutive windows containing nearly equal numbers of tokens. For each window, variation scores and entropy are recomputed from the stored token features using the local matching principle in \autoref{equ:score}, and $M_d$ is allocated across windows according to their token counts and entropy using the same integer allocation rule.

Within each window, farthest-point sampling selects anchors according to the allocated quota, starting from the token with the highest variation score. Subsequent anchors maximize their distance to the nearest selected anchor. The distance equally combines cosine feature distance, temporal distance normalized by the window duration, and Euclidean spatial distance normalized by the diagonal of the visual-token grid. The remaining tokens are assigned to their nearest anchors and aggregated as:
\begin{equation}
    \hat{x}_{a} = \frac{\sum_{x_i \in \mathcal{C}(a)} w_i \cdot x_i}{\sum_{x_i \in \mathcal{C}(a)} w_i}, \qquad a \in \mathcal{H},
\end{equation}
where $\mathcal{H}$ is the anchor set, $\mathcal{C}(a)$ contains the tokens assigned to anchor $a$, and $w_i$ is obtained by normalizing the variation score recomputed from the current window. Each updated anchor retains its original timestamp and spatial position while absorbing complementary evidence from its assigned tokens. No variation score is stored after recompression. Finally, the anchors are reordered by timestamp to form $\mathcal{V}^{d}_{k}$, preserving fine-grained temporal correspondence under the fixed memory capacity.

%% file: 4-experiment.tex
\begin{table}[!t]
    \centering
    \setlength{\tabcolsep}{1mm}
    \caption{Evaluation results on OVO-Bench. $^\dagger$ denotes the reproduced results.}
    \begin{tabular}{l|ccccccc|cccc|cccc|c}
        \toprule
        \multirow{2}{*}{\textbf{Model}} & \multicolumn{7}{c|}{\textbf{Real-Time}} & \multicolumn{4}{c|}{\textbf{Backward}} & \multicolumn{4}{c|}{\textbf{Forward}} & \multirow{2}{*}{\textbf{Overall}} \\ \cmidrule(lr){2-8} \cmidrule(lr){9-12} \cmidrule(lr){13-16}
         & OCR & ACR & ATR & STU & FPD & OJR & Avg. & EPM & ASI & HLD & Avg. & REC & SSR & CRR & Avg. & \\ \midrule
        Human & 94.0& 92.6 & 94.8 & 92.7 & 91.1 & 94.0 & 93.2 & 92.6 & 93.0 & 91.4 & 92.3 & 95.5 & 89.7 & 93.6 & 92.9 & 92.8 \\ \midrule
        \multicolumn{17}{l}{\textbf{\emph{Proprietary MLLMs}}} \\
        Gemini 1.5 Pro & 85.9 & 67.0 & 79.3 & 58.4 & 63.4 & 62.0 & 69.3 & 58.6 & 76.4 & 52.6 & 62.5 & 35.5 & 74.2 & 61.7 & 57.2 & 63.0 \\
        GPT-4o & 69.8 & 64.2 & 71.6 & 51.1 & 70.3 & 59.8 & 64.5 & 57.9 & 75.7 & 48.7 & 60.8 & 27.6 & 73.2 & 59.4 & 53.4 & 59.5 \\ \midrule
        \multicolumn{17}{l}{\textbf{\emph{Open-source Offline MLLMs}}} \\
        LLaVA-Video-7B & 69.1 & 58.7 & 68.8 & 49.4 & 74.3 & 59.8 & 63.5 & 56.2 & 57.4 & 7.5 & 40.4 & 34.1 & 70.0 & 60.4 & 54.8 & 52.9 \\
        Qwen2-VL-7B & 60.4 & 50.5 & 56.0 & 47.2 & 66.3 & 55.4 & 56.0 & 47.8 & 35.5 & 56.1 & 46.5 & 31.7 & 65.8 & 48.8 & 48.7 & 50.4 \\
        LongVU-7B & 53.7 & 53.2 & 62.9 & 47.8 & 68.3 & 59.8 & 57.6 & 40.7 & 59.5 & 4.8 & 35.0 & 12.2 & 69.5 & 60.8 & 47.5 & 46.7 \\ 
        Qwen2.5-VL-7B$^\dagger$ & 77.2 & 52.3 & 68.1 & 49.4 & 66.3 & 56.5 & 61.6 & 45.8 & 57.4 & 16.7 & 40.0 & 30.9 & 44.7 & 46.7 & 40.8 & 47.5 \\
        Qwen3.5-9B$^\dagger$ & 83.9 & 67.9 & 75.0 & 61.8 & 79.2 & 66.3 & 72.4 & 64.3 & 71.6 & 12.4 & 49.4 & 42.0 & 68.8 & 67.1 & 59.3 & 60.4 \\ \midrule
        \multicolumn{17}{l}{\textbf{\emph{Open-source Online MLLMs}}} \\
        Flash-VStream-7B & 24.2 & 29.4 & 28.5 & 33.7 & 25.7 & 28.8 & 28.4 & 39.1 & 37.2 & 5.9 & 27.4 & 8.0 & 67.3 & 60.0 & 45.1 & 33.6 \\
        VideoLLM-online-8B & 8.1 & 23.9 & 12.1 & 14.0 & 45.5 & 21.2 & 20.8 & 22.2 & 18.8 & 12.2 & 17.7 & - & - & - & - & - \\
        Dispider-7B & 57.7 & 49.5 & 62.1 & 44.9 & 61.4 & 51.6 & 54.6 & 48.5 & 55.4 & 4.3 & 36.7 & 18.1 & 37.4 & 48.8 & 34.7 & 41.8 \\
        TimeChatOnline-7B & 75.2 & 46.8 & 70.7 & 47.8 & 69.3 & 61.4 & 61.9 & 55.9 & 59.5 & 9.7 & 41.7 & 31.6 & 38.5 & 40.0 & 36.7 & 46.7\\
        StreamForest-7B & 68.5 & 53.2 & 71.6 & 47.8 & 65.4 & 60.9 & 61.2 & 58.9 & 64.9 & 32.3 & 52.0 & 32.8 & 70.6 & 57.1 & 53.5 & 55.6 \\
        FluxMem-7B & 81.2 & 59.6 & 70.7 & 53.4 & 75.2 & 63.0 & 67.2 & 50.2 & 62.8 & 27.4 & 46.8 & 29.7 & 45.5 & 62.5 & 45.9 & 53.3 \\
        Streamo-7B & 77.2 & 66.1 & 76.7 & 45.5 & 66.3 & 72.8 & 67.4 & 55.6 & 58.1 & 33.9 & 49.2 & 30.8 & 57.6 & 82.5 & 57.0 & 57.9 \\
        VST-7B & 80.5 & 55.1 & 72.4 & 55.1 & 76.2 & 64.1 & 67.2 & 56.9 & 64.9 & 48.4 & 56.7 & 33.0 & 66.9 & 62.1 & 54.0 & 59.3 \\
        R3-Streaming-7B & 87.9 & 70.6 & 73.3 & 59.6 & 69.3 & 70.7 & 71.9 & 51.2 & 65.5 & 37.1 & 51.3 & 45.1 & 57.1 & 49.6 & 50.6 & 57.9 \\
        VAM & 85.2 & 76.2 & 81.9 & 82.2 & 74.3 & 73.9 & 78.9 & 62.3 & 66.2 & 45.2 & 57.9 & 22.8 & 58.8 & 65.4 & 49.0 & 62.0 \\
        Thinking-QwenVL-7B & 74.1 & 57.2 & 68.1 & 55.3 & 75.0 & 58.3 & 64.7 & 48.0 & 56.3 & 28.8 & 44.3 & 29.1 & 39.3 & 40.0 & 36.1 & 52.5 \\
        WAT-7B & 81.2 & 48.3 & 70.7 & 48.3 & 74.0 & 65.2 & 64.7 & 58.9 & 64.9 & 11.8 & 45.2 & 36.9 & 70.1 & 60.4 & 55.8 & 55.2 \\
        OASIS-8B & 92.0 & 80.7 & 81.0 & 67.4 & 67.3 & 79.9 & 78.1 & 62.0 & 60.1 & 47.3 & 57.2 & - & - & - & - & - \\ 
        ThinkStream-7B & 87.9 & 59.6 & 75.0 & 53.9 & 70.3 & 67.9 & 69.1 & 51.2 & 64.2 & 66.7 & 60.7 & - & - & - & - & - \\
        SAVEMem-7B & 92.0 & 68.8 & 81.0 & 65.7 & 70.3 & 71.7 & 74.9 & 50.8 & 62.8 & 37.6 & 50.4 & - & - & - & - & - \\ 
        StreamOV-30B-A3B & 95.3 & 78.0 & 81.0 & 66.3 & 85.2 & 76.1 & 79.5 & 66.3 & 75.0 & 46.2 & 62.4 & 35.4 & 74.4 & 70.0 & 56.4 & 64.0 \\
        LyraV-7B & 74.5 & 65.9 & 67.1 & 50.3 & 68.2 & 62.3 & 64.7 & 56.4 & 67.9 & 10.0 & 44.8 & 33.1 & 45.1 & 52.0 & 43.4 & 51.0 \\ \midrule
        \textbf{\name-7B} & 87.9 & 61.5 & 73.3 & 51.7 & 78.2 & 70.1 & 70.4 & 57.9 & 65.5 & 27.4 & 50.3 & 35.4 & 51.8 & 62.1 & 49.8 & 56.8 \\
        \textbf{\name-7B-SFT} & 89.3 & 65.1 & 78.4 & 57.9 & 81.2 & 75.5 & 74.6 & 62.3 & 68.9 & 31.7 & 54.3 & 36.7 & 70.6 & 67.9 & 58.4 & 62.4 \\
        \textbf{\name-9B} & 89.9 & 75.2 & 80.2 & 70.2 & 83.2 & 73.4 & 78.7 & 69.7 & 77.7 & 28.5 & 58.6 & 46.6 & 73.5 & 75.4 & 65.1 & \textbf{67.5} \\
        \textbf{\name-9B-SFT} & 91.3 & 78.9 & 84.5 & 71.3 & 85.2 & 75.5 & 81.1 & 73.4 & 79.7 & 33.3 & 62.2 & 48.1 & 73.9 & 77.1 & 66.4 & \textbf{69.9} \\
        \bottomrule
    \end{tabular}
    \label{tab:ovobench}
\end{table}

\section{Experiments}
\subsection{Experiment Settings}
\textbf{Implementation Details.} We instantiate \name with Qwen3.5-9B~\citep{Qwen3.5} and Qwen2.5-VL-7B~\citep{Qwen2.5-VL}. Each SFT variant is fine-tuned for one epoch on a subset of Streamo-Instruct-465K~\citep{Streamo}. Videos are sampled at 1 FPS, with each frame represented by at most $N=256$ visual tokens, and all memories are updated every $L=128$ frames. The textual memory is limited to 1,024 tokens. Static memory uses $\tau_w=0.1$ and $\tau_c=0.9$ and has a capacity of $N$ tokens, corresponding to the visual-token budget of one frame. Dynamic memory uses $\rho=\frac{1}{16}$ and $\gamma=\frac{1}{2}$, yielding a per-cycle frame budget of $B=64$. Recompression uses $W=8$ consecutive windows, and the dynamic memory capacity is set to $M_d=256N$ tokens, corresponding to the visual-token budget of 256 frames. All experiments are conducted on 8 $\times$ 80GB NVIDIA A800 GPUs.

\textbf{Benchmarks.} We evaluate \name on two streaming and three offline long-video benchmarks. For streaming evaluation, we use OVO-Bench~\citep{OVO-Bench} and StreamingBench~\citep{StreamingBench}. OVO-Bench covers timestamp-aware tasks, including historical retrieval, real-time perception, and proactive response, whereas StreamingBench focuses on real-time reasoning in streaming scenarios. For offline evaluation, we use VideoMME~\citep{VideoMME}, LongVideoBench~\citep{LongVideoBench}, and MLVU~\citep{MLVU}. Together, these benchmarks cover diverse video durations, reasoning tasks, and application scenarios.

\begin{table}[!htbp]
    \centering
    \caption{Evaluation results on StreamingBench RealTime benchmark. $^\dagger$ denotes the reproduced results.}
    \begin{tabular}{l|cccccccccc|c}
        \toprule
        \textbf{Model} & \textbf{OP} & \textbf{CR} & \textbf{CS} & \textbf{ATP} & \textbf{EU} & \textbf{TR} & \textbf{PR} & \textbf{SU} & \textbf{ACP} & \textbf{CT} & \textbf{Overall} \\ \midrule
        Human & 89.5 & 92.0 & 93.6 & 91.5 & 95.7 & 92.5 & 88.0 & 88.8 & 89.7 & 91.3 & 91.5 \\ \midrule
        \multicolumn{12}{l}{\textbf{\emph{Proprietary MLLMs}}} \\
        Gemini 1.5 Pro & 83.4 & 77.9 & 89.2 & 81.7 & 79.2 & 83.9 & 83.9 & 60.3 & 74.9 & 49.2 & 77.4 \\
        GPT-4o & 80.7 & 77.0 & 86.7 & 73.8 & 76.0 & 85.5 & 75.0 & 70.7 & 66.0 & 43.1 & 74.5 \\
        Claude 3.5 Sonnet & 82.5 & 73.8 & 82.4 & 82.4 & 76.4 & 85.6 & 61.7 & 60.7 & 67.9 & 47.6 & 74.0 \\ \midrule
        \multicolumn{12}{l}{\textbf{\emph{Open-source Offline MLLMs}}} \\
        VILA-1.5-8B & 71.1 & 57.8 & 74.7 & 72.2 & 70.8 & 62.6 & 51.9 & 51.2 & 60.3 & 18.7 & 61.5 \\
        LongVA-7B & 73.0 & 66.4 & 66.5 & 74.8 & 65.2 & 62.9 & 60.2 & 56.9 & 56.7 & 37.8 & 63.1 \\
        MiniCPM-V-2.6-8B & 78.2 & 71.9 & 84.2 & 84.0 & 75.2 & 75.4 & 72.2 & 56.5 & 67.1 & 47.2 & 72.4 \\
        LLaVA-OneVision-7B & 82.8 & 77.3 & 83.2 & 83.3 & 72.1 & 74.8 & 73.2 & 68.3 & 71.1 & 42.0 & 74.3 \\
        Qwen2.5-VL-7B$^\dagger$ & 78.9 & 79.7 & 79.2 & 83.7 & 73.0 & 80.4 & 73.1 & 63.0 & 69.0 & 53.2 & 74.2 \\ 
        Qwen3.5-9B$^\dagger$ & 88.6 & 89.1 & 87.4 & 86.5 & 82.4 & 94.4 & 80.6 & 72.4 & 76.1 & 58.5 & 82.6 \\ \midrule
        \multicolumn{12}{l}{\textbf{\emph{Open-source Online MLLMs}}} \\
        Flash-VStream-7B & 28.9 & 28.1 & 25.7 & 26.5 & 31.7 & 23.4 & 25.0 & 24.4 & 27.5 & 25.9 & 26.6 \\
        VideoLLM-online-8B & 36.7 & 43.8 & 39.2 & 34.0 & 46.4 & 36.5 & 39.8 & 34.8 & 39.7 & 24.4 & 37.1 \\
        VideoScaffold & 41.9 & 37.6 & 42.6 & 40.5 & 51.5 & 35.5 & 37.7 & 44.9 & 42.7 & 34.6 & 41.0 \\
        LiveVLM-7B & 79.8 & 79.7 & 84.9 & 80.7 & 67.0 & 70.1 & 74.1 & 66.3 & 68.0 & 42.5 & 71.3 \\
        Dispider-7B & 74.9 & 75.5 & 74.1 & 73.1 & 74.4 & 59.9 & 76.1 & 62.9 & 62.2 & 45.8 & 67.6 \\
        MuKV-7B & 74.0 & 78.2 & 72.2 & 71.8 & 64.8 & 55.5 & 66.7 & 58.9 & 59.4 & 39.4 & 64.4 \\
        Thinking-QwenVL-7B & 70.3 & 66.7 & 80.0 & 78.0 & 79.3 & 68.7 & 78.3 & 68.2 & 72.3 & 52.4 & 71.6 \\
        ViSpeak-7B & 79.8 & 88.3 & 83.3 & 81.1 & 76.4 & 75.1 & 70.4 & 65.9 & 77.3 & 34.2 & 74.4 \\
        ThinkStream-3B & 83.7 & 70.3 & 76.0 & 82.7 & 76.7 & 78.2 & 76.9 & 70.7 & 74.4 & 45.2 & 75.0 \\
        TimeChat-Online-7B & 80.8 & 79.7 & 80.8 & 83.3 & 74.8 & 78.8 & 78.7 & 64.2 & 68.8 & 58.0 & 75.3 \\ 
        FluxMem-7B & 80.2 & 81.1 & 81.4 & 85.3 & 78.0 & 83.8 & 80.6 & 65.9 & 69.6 & 52.1 & 76.4 \\
        StreamForest-7B & 83.1 & 82.8 & 82.7 & 84.3 & 77.5 & 78.2 & 76.9 & 69.1 & 75.6 & 54.4 & 77.3 \\
        WAT-7B & 82.9 & 78.9 & 85.5 & 84.2 & 76.6 & 83.8 & 83.3 & 73.2 & 72.4 & 45.7 & 77.7 \\
        VST-7B & 85.4 & 82.0 & 86.4 & 89.1 & 74.2 & 87.2 & 82.4 & 73.1 & 73.9 & 47.3 & 79.5 \\ \midrule
        \textbf{\name-7B} & 84.3 & 85.9 & 82.6 & 85.9 & 78.0 & 83.8 & 77.8 & 70.7 & 73.0 & 62.8 & 79.1 \\
        \textbf{\name-7B-SFT} & 85.6 & 88.3 & 84.5 & 87.2 & 79.9 & 85.4 & 79.6 & 73.2 & 75.3 & 64.9 & 80.9 \\
        \textbf{\name-9B} & 90.0 & 92.2 & 89.9 & 88.8 & 84.3 & 94.7 & 85.2 & 76.4 & 80.7 & 65.4 & \textbf{85.5} \\
        \textbf{\name-9B-SFT} & 91.3 & 93.0 & 90.9 & 89.1 & 85.5 & 96.6 & 86.1 & 78.9 & 81.3 & 67.0 & \textbf{86.7} \\
        \bottomrule
    \end{tabular}
    \label{tab:streamingbench}
\end{table}

\subsection{Main Results}
\textbf{Streaming Video Benchmarks.} As shown in \autoref{tab:ovobench} and \autoref{tab:streamingbench}, \name consistently improves both backbones. With Qwen2.5-VL-7B, \name-7B raises the overall score from 47.5\% to 56.8\% on OVO-Bench and from 74.2\% to 79.1\% on StreamingBench. After SFT, \name-7B-SFT achieves 62.4\% and 80.9\%, surpassing the strongest prior 7B method, VST-7B, by 3.1\% and 1.4\%, respectively. On OVO-Bench, it also improves real-time perception, backward tracing, and forward active responding over the reproduced backbone by 13.0\%, 14.3\%, and 17.6\%, demonstrating consistent benefits across temporal reasoning tasks. With Qwen3.5-9B, \name achieves 67.5\% and 85.5\% on the two benchmarks, increasing to 69.9\% and 86.7\% after SFT. Both variants outperform all compared methods, with \name-9B-SFT narrowing the gap to human performance on StreamingBench to 4.8\%. These results demonstrate that the memory design generalizes across backbone capacities and training settings.

\textbf{Offline Long-video Benchmarks.} Although designed for streaming video understanding, \name also transfers effectively to offline long-video benchmarks, as shown in \autoref{tab:offline}. Without SFT, it improves both backbones by 3.9--7.0\% across the three benchmarks, while the SFT variants achieve the best overall results. On LongVideoBench, FluxMem directly samples 1,024 frames at inference, potentially omitting relevant events outside the sampled observations. In contrast, \name integrates successive chunks into textual and visual memories that retain long-term semantics, persistent scene content, and transient visual evidence.

\begin{table}[!htbp]
    \centering
    \caption{Evaluation results on VideoMME (\emph{w/o} subtitles), LongVideoBench and MLVU. $^\dagger$ denotes the reproduced results.}
    \begin{tabular}{l|ccc}
        \toprule
        \textbf{Model} & \textbf{VideoMME} & \textbf{LongVideoBench} & \textbf{MLVU} \\ \midrule
        \multicolumn{4}{l}{\textbf{\emph{Proprietary MLLMs}}} \\
        Gemini 1.5 Pro & 75.0 & 64.0 & - \\
        GPT-4o & 71.9 & 66.7 & 64.6 \\ \midrule
        \multicolumn{4}{l}{\textbf{\emph{Open-source Offline MLLMs}}} \\
        VILA-1.5-8B & 48.9 & 47.9 & 44.7 \\
        LongVA-7B & 54.3 & 56.3 & 56.3 \\
        LLaVA-Video-7B & 62.6 & 58.2 & 70.8 \\
        Qwen2.5-VL-7B$^\dagger$ & 62.9 & 55.5 & 67.1 \\
        Qwen3.5-9B$^\dagger$ & 70.1 & 64.0 & 79.3 \\ \midrule
        \multicolumn{4}{l}{\textbf{\emph{Open-source Online MLLMs}}} \\
        Flash-VStream-7B & 61.2 & - & - \\
        VideoLLM-online-8B & 52.8 & - & - \\
        VideoScaffold & 43.3 & - & 49.5 \\
        LiveVLM-7B & 59.6 & 56.1 & 68.1 \\
        Dispider-7B & 57.2 & - & 61.7 \\
        Thinking-QwenVL-7B & 67.7 & 62.0 & 68.3 \\
        TimeChatOnline-7B & 63.3 & 57.7 & 65.4 \\
        StreamForest-7B & 61.4 & - & 70.0 \\
        FluxMem-7B & 65.3 & 61.1 & 73.1 \\
        Streamo-7B & 67.9 & 59.2 & - \\
        VST-7B & 64.9 & 58.0 & - \\
        R3-Streaming-3B & 65.5 & - & 70.6 \\
        ThinkStream-3B & 61.9 & 56.4 & - \\
        WAT-7B & 62.4 & - & 63.9 \\
        LyraV-7B & 60.9 & 56.8 & - \\ \midrule
        \textbf{\name-7B} & 66.8 & 61.9 & 74.1 \\
        \textbf{\name-7B-SFT} & 69.2 & 64.1 & 75.6 \\
        \textbf{\name-9B} & \textbf{74.9} & \textbf{69.1} & \textbf{84.4} \\
        \textbf{\name-9B-SFT} & \textbf{76.7} & \textbf{70.5} & \textbf{84.6} \\
        \bottomrule
    \end{tabular}
    \label{tab:offline}
\end{table}

\subsection{Ablation Study}
\autoref{tab:ablation_qwen35} summarizes three ablation studies based on Qwen3.5-9B: the contributions of different memory components, the effect of entropy-aware budget allocation, and a controlled comparison with FluxMem under the same backbone.

\begin{table}[!htbp]
    \centering
    \caption{Ablation studies on OVO-Bench, StreamingBench, and VideoMME.}
    \begin{tabular}{lccc}
        \toprule
        \textbf{Method} & \textbf{OVO-Bench} & \textbf{StreamingBench} & \textbf{VideoMME} \\ \midrule
        Qwen3.5-9B & 60.4 & 82.6 & 70.1 \\
        Qwen3.5-9B-SFT & 62.0 & 83.5 & 72.6 \\
        \textbf{\name-9B} & \textbf{67.5} & \textbf{85.5} & \textbf{74.9} \\
        \textbf{\name-9B-SFT} & \textbf{69.9} & \textbf{86.7} & \textbf{76.7} \\ \midrule
        \multicolumn{4}{l}{\textbf{\emph{Memory Components Based on Qwen3.5-9B}}} \\
        \emph{w/} Textual Memory & 62.6 & 83.3 & 72.2 \\
        \emph{w/} Static Visual Memory & 63.1 & 84.1 & 71.6 \\
        \emph{w/} Dynamic Visual Memory & 64.5 & 84.3 & 73.5 \\
        \emph{w/} Dual Visual Memory & 65.4 & 84.7 & 73.8 \\ \midrule
        \multicolumn{4}{l}{\textbf{\emph{Entropy-aware Budget Allocation Based on \name-9B}}} \\
        Uniform Allocation & 66.9 & 84.4 & 74.0 \\
        Uniform Allocation-SFT & 67.7 & 84.9& 75.1 \\ \midrule
        \multicolumn{4}{l}{\textbf{\emph{Comparison with FluxMem Based on Qwen3.5-9B}}} \\ 
        FluxMem & 63.4 & 83.2 & 70.5 \\
        FluxMem-SFT & 65.3 & 83.9 & 72.8 \\
        \bottomrule
    \end{tabular}
    \label{tab:ablation_qwen35}
\end{table}

\textbf{Memory Components.} \autoref{tab:ablation_qwen35} evaluates the contribution of each memory component. All three memories consistently improve the backbone, with dynamic visual memory providing the strongest individual gains, highlighting the importance of preserving transient events. Combining static and dynamic memories performs better than either alone, confirming that persistent scene context and temporal changes provide complementary evidence. Adding textual memory further improves all benchmarks by supplying compact long-term semantic context, yielding the best overall performance.

\textbf{Entropy-aware Budget Allocation.} We further evaluate the entropy-aware budget allocation strategy for dynamic memory compression. Under the same memory budget, uniform allocation reduces the scores of \name-9B by 0.6\%, 1.1\%, and 0.9\% on OVO-Bench, StreamingBench, and VideoMME, respectively; for \name-9B-SFT, the corresponding reductions are 2.2\%, 1.8\%, and 1.6\%. These consistent gains demonstrate the benefit of allocating memory according to the temporal complexity of video segments.

\textbf{Comparison with FluxMem.} Under the same Qwen3.5-9B backbone, \name outperforms FluxMem by 4.1\%, 2.3\%, and 4.4\% on OVO-Bench, StreamingBench, and VideoMME, respectively; after SFT, the gains are 4.6\%, 2.8\%, and 3.9\%. FluxMem achieves an SFT gain on StreamingBench comparable to that reported with Qwen2.5-VL-7B, validating our implementation. Its limited improvements likely stem from focusing on visual-token compression without explicitly retaining both semantic context and fine-grained evidence, which are essential for StreamingBench’s contextual queries and VideoMME’s long-duration videos. In contrast, \name preserves both forms of history through complementary textual and visual memories.

\subsection{Further Analysis}
\begin{figure}[!htbp]
    \centering
    \includegraphics[width=.8\columnwidth]{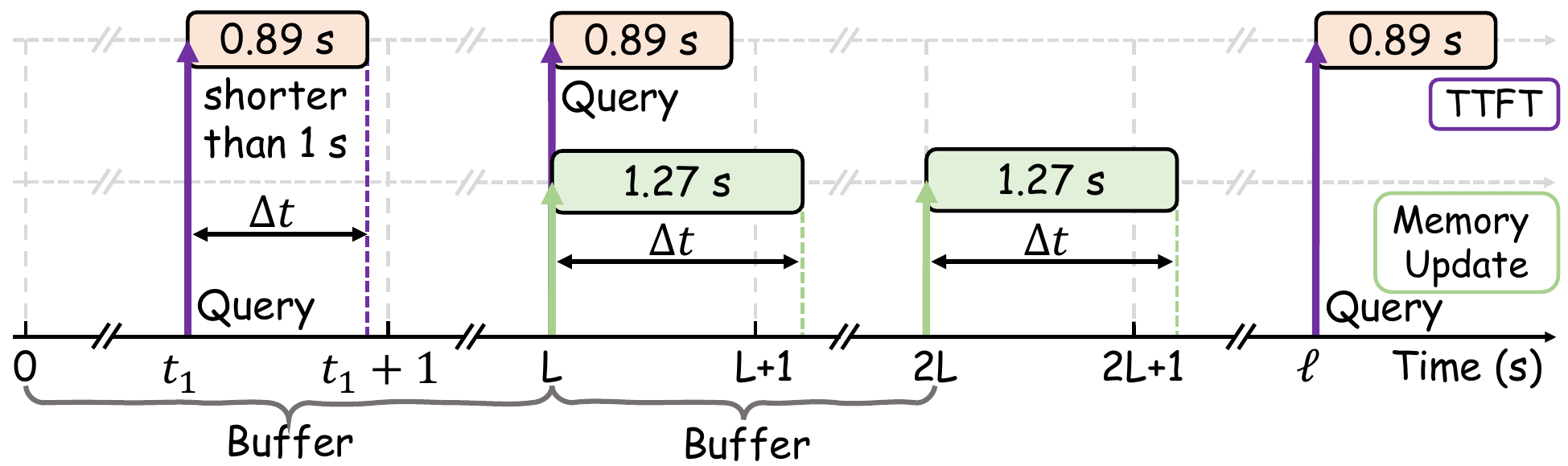}
    \caption{Efficiency analysis of \name. Sampled at 1 FPS.}
    \label{fig:efficiency}
\end{figure}

\textbf{Efficiency.} As shown in \autoref{fig:efficiency}, \name achieves an average time to first token (TTFT) of 0.89\,s on OVO-Bench, allowing response generation to begin before the next sampled frame at 1 FPS on average. Query answering and memory updating use independent processing paths and can run concurrently. Consequently, the 1.27\,s memory update does not increase query latency. These results demonstrate that \name supports responsive interaction while continuously maintaining long-term memory.

\begin{figure}[!htbp]
    \centering
    \includegraphics[width=0.7\columnwidth]{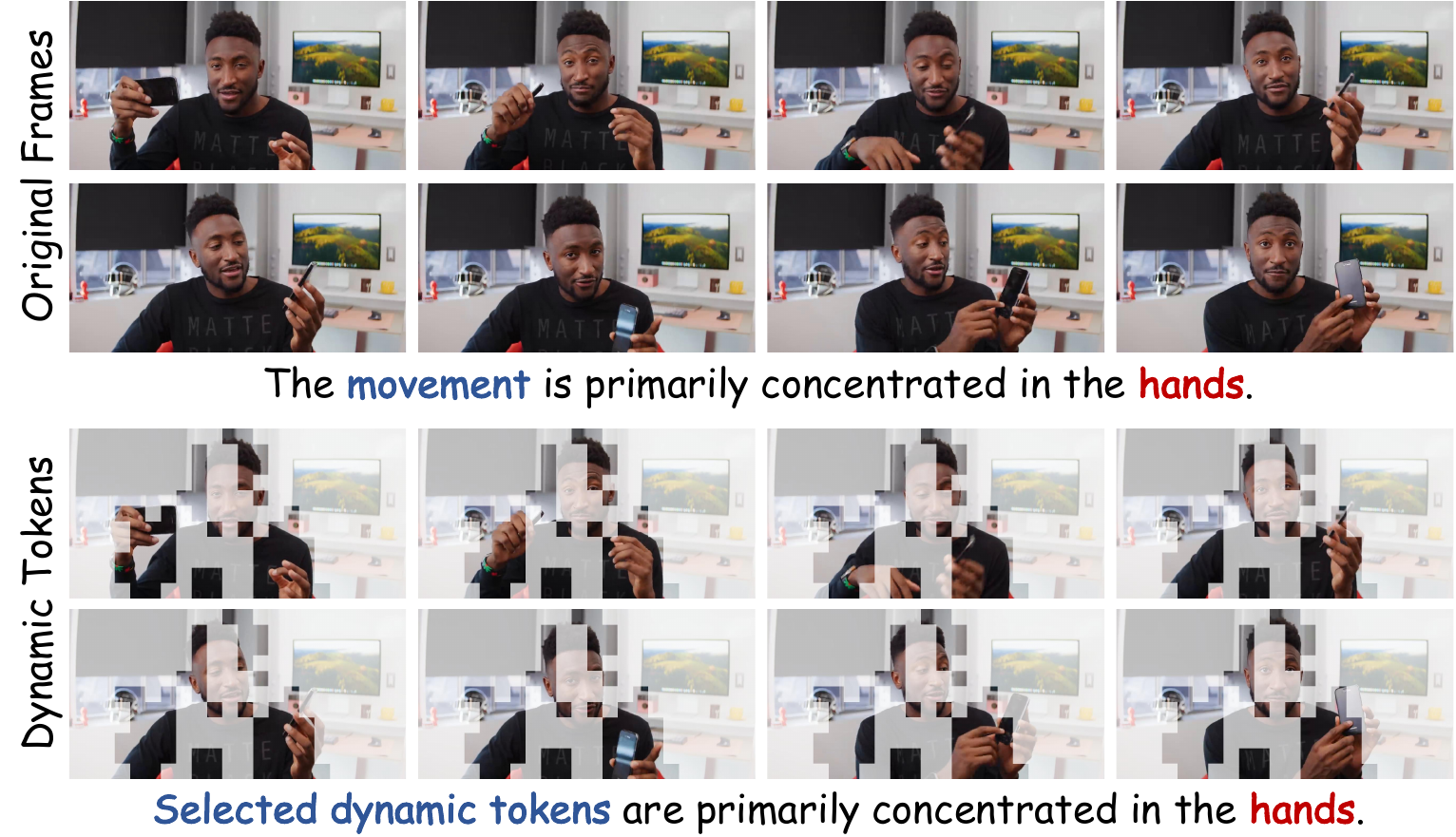}
    \caption{Visualization of selected dynamic tokens.}
    \label{fig:visualization}
\end{figure}

\textbf{Qualitative Visualization.} \autoref{fig:visualization} visualizes the dynamic tokens identified by \name across successive frames. The dynamic positions concentrate on regions exhibiting temporal changes, particularly hand-object interactions, while most stable background regions are excluded. This illustrates that the proposed decomposition preserves transient visual evidence while reducing redundant static content.

%% file: 5-conclusion.tex
\section{Conclusion}
In this paper, we introduced \name, a long-term textual-visual memory framework for streaming video understanding. \name recursively accumulates semantic context in textual memory and retains historical visual evidence through complementary static and dynamic memories, consolidating static content via spatiotemporal merging and preserving transient events via entropy-aware temporal compression. Extensive experiments demonstrate state-of-the-art performance on streaming benchmarks, consistent gains across different backbones, and effective transfer to offline long-video understanding.

%% file: 6-acknowledgments.tex
\section*{Acknowledgments}
This work was supported by National Natural Science Foundation of China (No. 62376102).

%% file: appendix.tex
\section{Experiments}
We study the effect of the buffer length $L$ using \name-9B-SFT while keeping all other settings fixed. As shown in \autoref{tab:buffer_length}, performance generally improves as $L$ increases to 128, which achieves the best results on StreamingBench and VideoMME. Although $L=256$ slightly improves OVO-Bench, it performs worse on the other two benchmarks, suggesting that overly long buffers delay memory updates and may aggregate temporally heterogeneous content. We therefore adopt $L=128$ as the default setting.

\begin{table}[!htbp]
    \centering
    \begin{tabular}{cccc}
        \toprule
        \textbf{Buffer Length $L$} & \textbf{OVO.} & \textbf{Streaming.} & \textbf{VideoMME} \\
        \midrule
        32  & 68.2 & 86.0 & 76.2 \\
        64  & 68.7 & 85.9 & 76.3 \\
        128 & 69.9 & \textbf{86.7} & \textbf{76.7} \\
        256 & \textbf{70.1} & 86.4 & 76.1\\
        \bottomrule
    \end{tabular}
    \caption{Effect of the buffer length $L$ on OVO-Bench, StreamingBench, and VideoMME using \name-9B.}
    \label{tab:buffer_length}
\end{table}

\section{Visualizations}
\begin{figure}[!htbp]
    \centering
    \includegraphics[width=0.8\columnwidth]{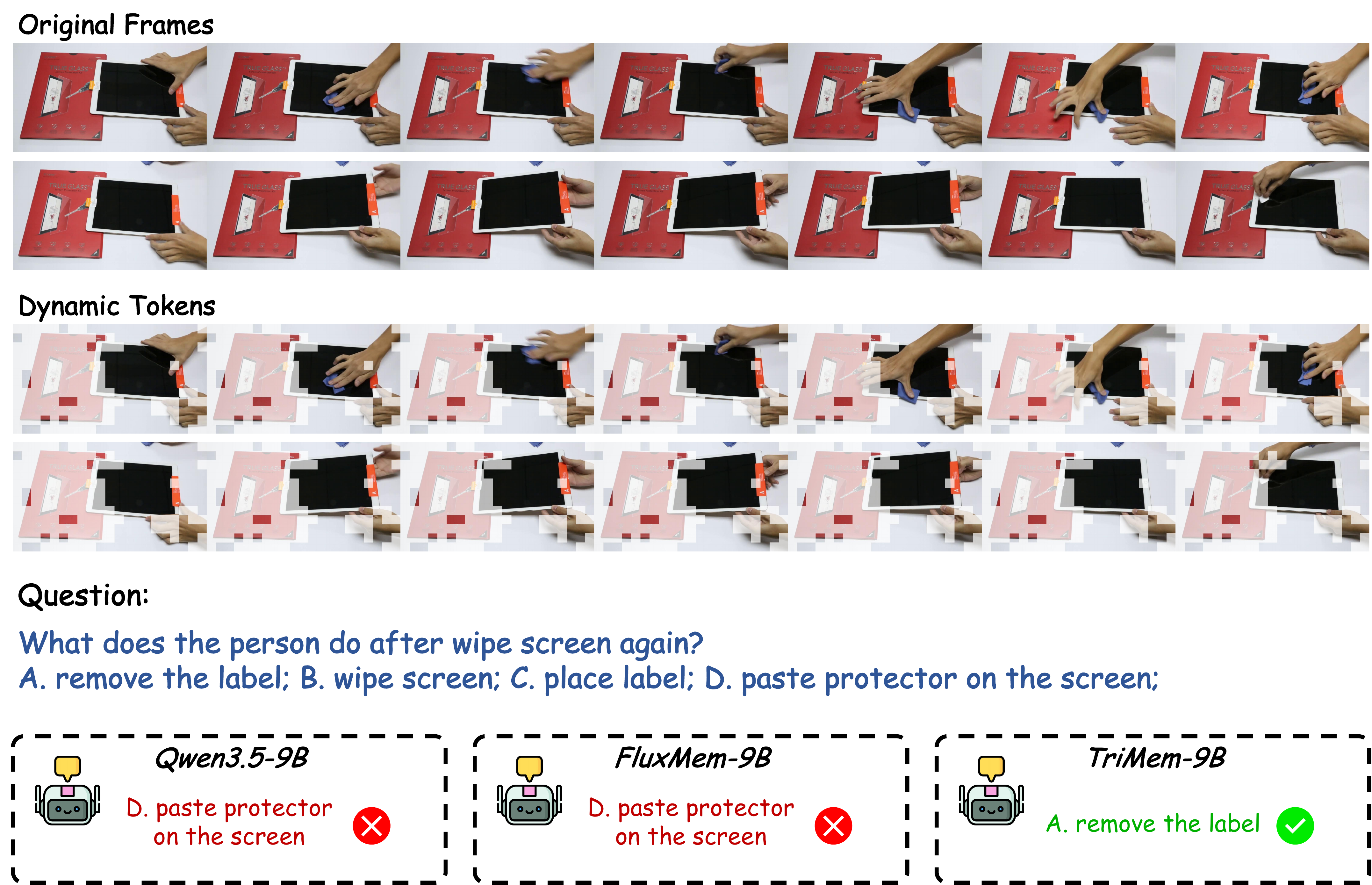}
    \caption{Qualitative comparison on a question requiring fine-grained temporal reasoning. \name retains dynamic tokens around the hand-screen interaction and correctly identifies the subsequent action, whereas Qwen3.5-9B and FluxMem-9B produce incorrect answers.}
    \label{fig:qualitative_comparison}
\end{figure}

\autoref{fig:qualitative_comparison} compares the responses of Qwen3.5-9B~\citep{Qwen3.5}, FluxMem-9B~\citep{FluxMem}, and \name-9B to a question about the action following the second screen-wiping step. Both Qwen3.5-9B and FluxMem-9B incorrectly predict that the person applies the screen protector, whereas \name-9B correctly identifies that the person removes the label. The retained dynamic tokens concentrate on the hand-screen interaction while suppressing redundant background regions, illustrating the benefit of preserving fine-grained temporal evidence.

